\pdfoutput=1
\RequirePackage[table]{xcolor}
\documentclass[journal,twoside,web]{ieeecolor}
\usepackage{generic}
\usepackage[utf8]{inputenc}\usepackage[T1]{fontenc}
\usepackage[table]{xcolor}\usepackage{amsmath,amssymb,booktabs,graphicx,url,balance,textcomp,array,cite}
\usepackage[colorlinks=true,allcolors=black]{hyperref}\usepackage{orcidlink}%
\graphicspath{{figures/}}
\definecolor{agentblue}{HTML}{2A5CA8}\definecolor{clsorange}{HTML}{D2691E}\definecolor{readgrey}{HTML}{555555}\definecolor{pathgreen}{HTML}{1A9A8A}

\usepackage{etoolbox}
\makeatletter
\patchcmd{\thebibliography}{\section*{\color{black}}}{\section*{References}}{}{\PackageError{main}{reference heading patch failed}{}}
\patchcmd{\ps@titlepagestyle}{\includegraphics[scale=.65]{\logoname.eps}}{\vrule width0pt height22.1pt\hskip35.75pt}{}{\PackageError{main}{logo patch failed}{}}
\makeatother
\usepackage{eso-pic}
\AddToShipoutPictureBG*{\AtPageUpperLeft{\raisebox{-0.27in}{\makebox[\paperwidth]{\scriptsize This work has been submitted to the IEEE for possible publication. Copyright may be transferred without notice, after which this version may no longer be accessible.}}}}
\begin{document}
\bstctlcite{IEEEexample:BSTcontrol}
\title{HistoGym: Benchmarking Whole-Slide Navigation Agents Against Pathologists under an Observation Budget}
\author{Zhi-Bo~Liu\,\orcidlink{0000-0003-2348-3677}, Yuchen~Zhang\,\orcidlink{0009-0003-6855-9775}, Jia~Shen\,\orcidlink{0009-0006-4517-0048}, Jizhao~Wang\,\orcidlink{0000-0002-5061-0021}, Qidong~Liu\,\orcidlink{0000-0002-0751-2602}, and Chen~Li\,\orcidlink{0000-0002-0079-3106}
\thanks{This work was supported by the Noncommunicable Chronic Diseases--National Science and Technology Major Project under Grant 2025ZD0544800/2025ZD0544801, by the Fundamental Research Funds for the Central Universities under Grant xzy012026032, and by the Xi'an Jiaotong University Kunpeng \& Ascend Center of Cultivation. \textit{(Corresponding authors: Qidong Liu; Chen Li.)}}%
\thanks{Z.-B. Liu, Y. Zhang, J. Shen, Q. Liu and C. Li are with the School of Computer Science and Technology, Xi'an Jiaotong University, Xi'an, Shaanxi, China (e-mail: zhiboliu@stu.xjtu.edu.cn; zyc20000201@stu.xjtu.edu.cn; shenjia@stu.xjtu.edu.cn; liuqidong@xjtu.edu.cn; cli@xjtu.edu.cn). C. Li is also with the Institute of Intelligent Medicine, Chinese Academy of Medical Sciences, Beijing, China.}%
\thanks{J. Wang is with the Department of Thoracic Surgery, The First Affiliated Hospital of Xi'an Jiaotong University, Xi'an, Shaanxi, China (e-mail: wangjz1104@xjtu.edu.cn).}}
\markboth{}{Liu \MakeLowercase{\textit{et al.}}: HistoGym: Navigation Agents and Pathologists under an Observation Budget}
\maketitle
\begin{abstract}
Pathologists find a lesion by viewing a small part of a slide at changing magnifications, whereas most models read every high-magnification tile. Navigation models are proliferating, but they were tested on different data and tasks and cannot be compared with one another or with pathologists. We formulate whole-slide navigation as a sequential decision problem on the image pyramid: an agent pans and zooms from a starting window to a tumour tile at twenty-fold magnification, and its cost is the number of tiles it views. We present HistoGym, an open benchmark with verified-solvable episodes at nine starting-window sizes and three lesion sizes on public breast-cancer lymph-node slides. It compares six families of methods with the recorded viewing of nineteen pathologists on the same slides. The results reveal a divide. Methods that score candidate regions with a tile-level tumour classifier find more lesions the more they view, reaching 87\% near the budget at which pathologists bring the lesion into view in 77\% of readings. Agents trained by reinforcement or imitation learning, or driven by vision--language models, find at most 24\% of lesions from the whole slide, and all fall below 50\% once the starting window reaches 8 mm. One low-magnification view shows whether tumour lies below it but not which way to move; direction comes from comparing candidates, which these agents do not learn. As this explanation predicts, scoring every tile at a magnification where small lesions are visible raises classifier-guided search from 34\% to 87\%. HistoGym is available on \href{https://github.com/zhibo-liu/histogym}{GitHub}.

\end{abstract}
\begin{IEEEkeywords}
Computational pathology, whole-slide images, lymph-node metastasis, reinforcement learning, vision--language agents, benchmark, pathologist viewing behaviour.
\end{IEEEkeywords}
\section{Introduction}\label{introduction}

A pathologist does not read every cell of a slide. To find metastases in a lymph node, the pathologist surveys the node at low magnification, moves to the regions that look abnormal and confirms tumour cells at high magnification. Nineteen pathologists reading CAMELYON16 slides spent 79\% of their viewing time at 5$\times$ or below \cite{pathogaze}. We call this search \emph{whole-slide navigation}. It is what makes a gigapixel slide readable in minutes.

\begin{figure*}[t]
\centering
\includegraphics[width=\textwidth, trim=0 0.2bp 0 3.6bp, clip]{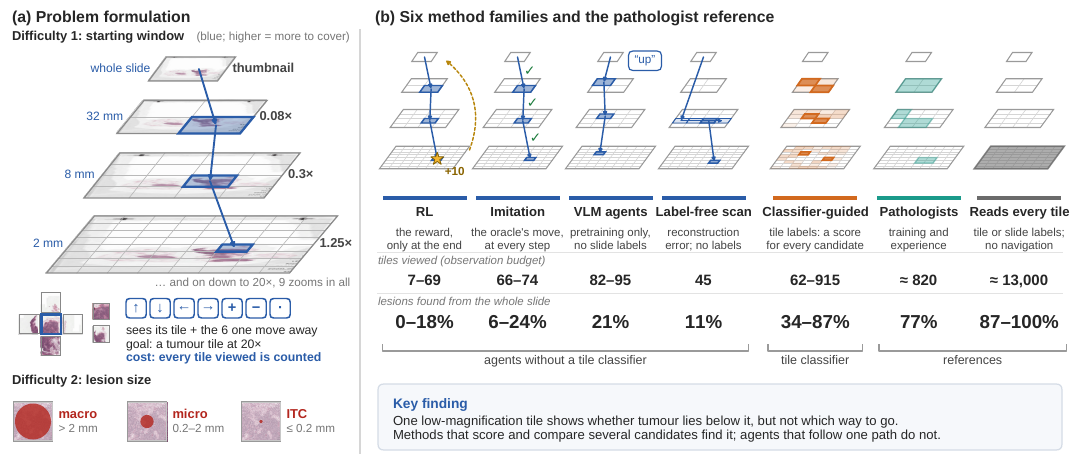}
\caption{\textbf{Whole-slide navigation in HistoGym.} (a) An agent pans and zooms from the top tile of a starting window to a tumour tile at 20$\times$; every tile it views is counted. (b) The methods compared: tiles viewed and lesions found from the whole slide.}\label{fig:overview}
\end{figure*}

Computational pathology takes the opposite route. It cuts the slide into about ten thousand tiles at 20$\times$, encodes each tile with a pretrained network and aggregates the tiles with multiple instance learning \cite{abmil,uni}. This is accurate, but it reads every tile, which a compact encoder can afford and the vision--language models now used to reason about slides cannot. Models that navigate instead, panning and zooming to choose what to read, have therefore proliferated \cite{agenticpathreview}. Since 2023 at least ten have been trained by reinforcement learning (RL) \cite{rlogist,historl,adaptivepath,wsilab}, trained to imitate pathologists \cite{pean,pathologycot,pathpilot} or built on vision--language models (VLMs) \cite{giant,pathnavigate,planpath}. Each was evaluated on its own slides, task, metric and unit of cost, and none against pathologists on the same slides. Which source of guidance works, and how far any of them is from a pathologist, has not been measured. Existing benchmarks do not fill this gap (Table I). Pathology challenges score what a model outputs for a slide, not how it views the slide \cite{camelyon16}, and the closest navigation benchmarks test one kind of agent and hold no record of pathologists' viewing \cite{evipathbench,wsilab}.

This paper provides that measurement. We formulate whole-slide navigation as a sequential decision problem on the image pyramid: an agent occupies one tile, sees it and the tiles one move away, pans or zooms, and must reach a tumour tile at 20$\times$. Its cost is the \emph{observation budget}, the number of distinct tiles it views, a unit that applies equally to a learned agent, a search rule and a pathologist. HistoGym implements this formulation as an open benchmark (Fig. 1). Its episodes are verified solvable and graded along two axes, the size of the starting window and the size of the lesion. Six families of methods run on the same episodes, next to the recorded viewing of 19 pathologists on the same slides \cite{pathogaze}. HistoGym is version 2.0 of an environment we released in 2024 \cite{histogym2024}. To our knowledge, it is the first benchmark that compares navigation agents with one another and with pathologists on the same slides and in the same unit of cost.

The comparison gives a clear answer. Classifier-guided methods, which score the candidate regions in view with a tile-level tumour classifier, find more lesions the more they view: 47\% of the lesions at about 65 tiles and 87\% at about 900, near the budget at which pathologists bring the lesion into view in 77\% of readings. Agents without such a classifier find at most 24\% of the lesions from the whole slide, and every one of them falls below one half once the starting window reaches 8 mm. The amount of supervision does not explain the gap, because the best of these agents was shown the correct move in every state it visited. Our analysis points to direction instead. One low-magnification view shows whether tumour lies below it, but not which way to move. Direction comes from comparing several candidates, and the agents do not learn this comparison even when they are given the classifier's scores. The explanation passes a direct test: the same classifiers find 34\% of the lesions when they follow one path down from the thumbnail and 87\% when they first compare every tile at 5$\times$, where small lesions are visible. The benchmark is not solved, since no method finds three in four lesions within 4\% of a slide.

Our contributions are as follows.

\begin{itemize}

\item
  We formulate whole-slide navigation as a partially observable decision problem on the image pyramid with the observation budget as its cost, so that learned agents, search rules and pathologists are measured in one unit (Sec. III-A).
\item
  We present HistoGym, an open benchmark with verified-solvable episodes at nine starting-window sizes and three lesion sizes on three public cohorts, six families of methods and a pathologist reference (Secs. III-B to III-F).
\item
  Our evaluation reveals that navigation succeeds only where candidates are scored and compared, explains why agents trained by reward or by imitation fall short, and validates the explanation with a direct test (Secs. IV and V).
\end{itemize}

\section{Related Work}\label{related-work}

\begin{figure*}[t]
\centering
\includegraphics[width=\textwidth, trim=0 2.2bp 0 9.4bp, clip]{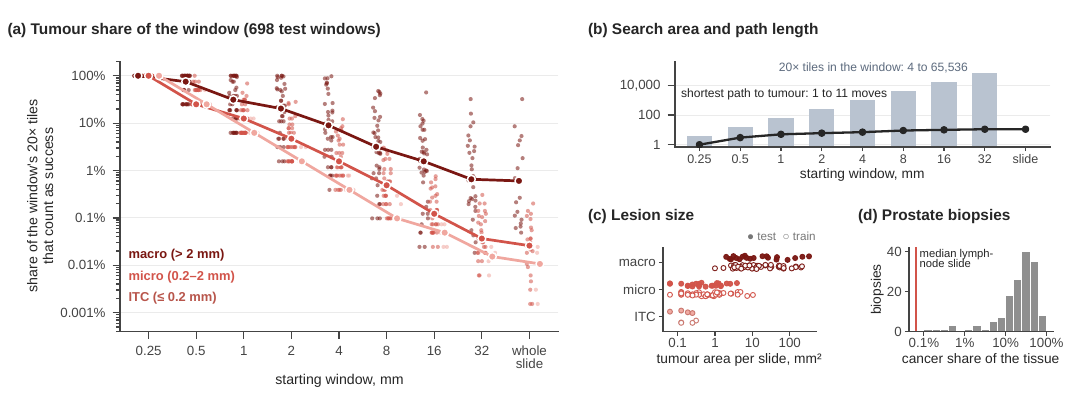}
\caption{\textbf{The two difficulty axes of HistoGym.} (a) Share of each window's 20$\times$ tiles that count as success (dots: windows; lines: class medians). (b) The 20$\times$ tiles in a window against the median shortest path. (c) Tumour area per slide. (d) Cancer share of the tissue in the PANDA biopsies.}\label{fig:data}
\end{figure*}

\subsection{Whole-Slide Image Navigation}\label{whole-slide-image-navigation}

Most slide-level models do not navigate: they embed every 20$\times$ tile and aggregate the embeddings with multiple instance learning (MIL) \cite{abmil}. Coarse-to-fine models pass only the highest-attention tiles of a low-magnification level to the next level \cite{pathctm}, and RLogist learns with RL which regions to read \cite{rlogist}. Neither treats the pyramid as a space in which a model moves.

Navigation models do, and they differ in what tells them where to go. RL agents pan and zoom under a reward: HistoRL on private lung slides \cite{historl} and its segmentation variant \cite{historlseg}, AdaptivePath with a VLM reader \cite{adaptivepath}, and WSI-Lab, an environment for benign-versus-malignant diagnosis whose observation includes a slide overview and a visit map \cite{wsilab}.\begin{table}[!h]\centering\scriptsize\setlength{\tabcolsep}{2.4pt}\caption{HistoGym and the closest pathology benchmarks.}\label{tbl:related}
\begin{tabular}{@{}l l l l l@{}}
\toprule
Benchmark & Scores & Methods & From pathologists & Cost unit\tabularnewline
\midrule

CAMELYON16 \cite{camelyon16} & slide output & classifiers & diagnoses & ---\tabularnewline
EviPathBench \cite{evipathbench} & evidence regions & VLMs & annotations & regions\tabularnewline
WSI-Lab \cite{wsilab} & navigation & RL & --- & ---\tabularnewline
HistoGym, 2024 \cite{histogym2024} & navigation & RL & --- & ---\tabularnewline
\textbf{HistoGym (ours)} & \textbf{navigation} & \textbf{six families} & \textbf{viewing} & \textbf{tiles viewed}\tabularnewline
\bottomrule
\end{tabular}
\par\vspace{2pt}\parbox{\linewidth}{\scriptsize As reported in each paper. Only HistoGym verifies that every episode is solvable.}\end{table}
JevNavAgent refines a small VLM by RL and localises 22\% of the CAMELYON16 test metastases within 12 views \cite{jevnavagent}. Imitation agents learn from demonstrations: from pathologists' eye gaze by inverse RL \cite{pean}, from viewer logs \cite{pathologycot}, from reading behaviour that trains a localiser \cite{pathpilot} and from a stronger model queried at the agent's own states \cite{stager}. VLM agents keep the vision model frozen and take direction from a language-model planner or from a statistic computed over the slide \cite{giant,pathnavigate,planpath,mmnavagent,beacon}. Each work reports its own slides, budget and success rule, so the numbers cannot be compared. HistoGym runs the three kinds of agent on the same episodes and counts their cost in one unit.

\subsection{Benchmarks in Computational Pathology}\label{benchmarks-in-computational-pathology}

Public challenges gave slide-level analysis shared data and metrics. CAMELYON16 and CAMELYON17 compared algorithms with pathologists on lymph-node metastases \cite{camelyon16,camelyon17} and PANDA on prostate grading \cite{panda}. They score what a model outputs for a slide, not how it views the slide. EviPathBench \cite{evipathbench} is the closest benchmark to ours: it scores 19 VLM agents on gathering evidence in TCGA slides with a fixed number of regions per level. It includes no learned agents, no solvability guarantee and no record of pathologists' viewing.

Pathologists' viewing has been studied separately: experienced pathologists pick the regions worth magnifying within seconds \cite{krupinski}, and viewer logs and eye tracking show how readers differ in strategy and experience \cite{mercan2018,brunye2020}. PathoGaze1.0 \cite{pathogaze} publishes the viewing trajectories of 19 pathologists on CAMELYON16 slides, which lets HistoGym place a human reference on the agents' own slides. HistoGym thus scores what the benchmarks above do not, the path to the lesion and its cost (Table I).

\section{The HistoGym Benchmark}\label{the-histogym-benchmark}

\begin{figure*}[t]
\centering
\includegraphics[width=\textwidth, trim=0 5.8bp 0 0.7bp, clip]{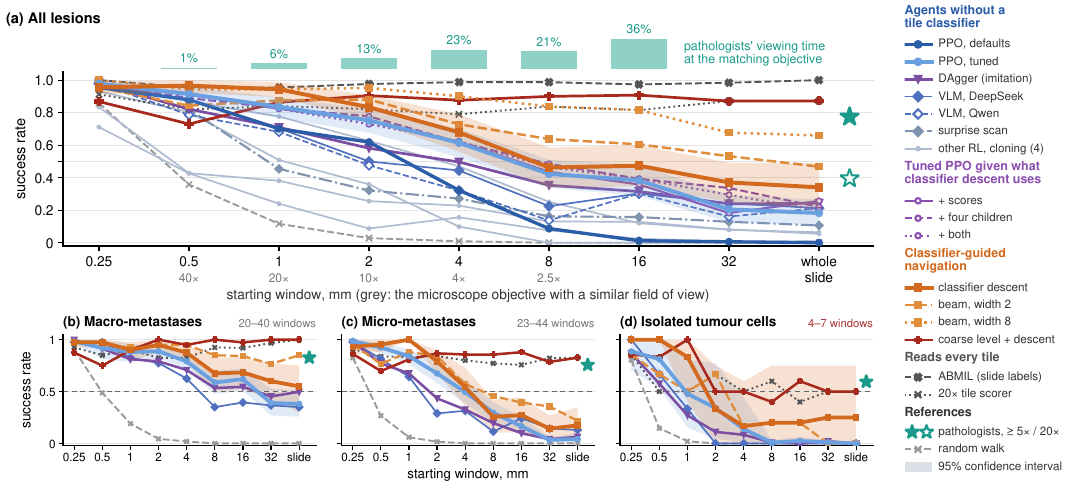}
\caption{\textbf{Every agent without a tile classifier falls below one half by the 8-mm window; classifier-guided methods that keep several candidates stay above it.} Bars in (a): pathologists' viewing time at the matching objective. Dashed lines: one half. Numbers: Table IV.}\label{fig:ladder}
\end{figure*}

\subsection{Problem Formulation}\label{problem-formulation}

\textbf{Slide pyramid.} A scanned slide is stored as an image pyramid with levels \(\ell = 0, \dots, K\). Level \(K\) is the 20$\times$ scan (0.49 \textmu m per pixel), and each level above it halves the resolution. Every level is cut into 256-pixel tiles, so a tile is a triple \(u = (\ell, x, y)\) with one parent at level \(\ell - 1\) and four children at level \(\ell + 1\). A 20$\times$ tile is about 125 \textmu m across. We write \(T\) for the region that pathologists annotated as tumour.

\textbf{Decision process.} Whole-slide navigation is a partially observable Markov decision process. The state \(s_t = (u_t, W)\) holds the tile \(u_t\) that the agent occupies and its \emph{starting window} \(W\), which is a tile \(r\) together with all its descendants. An episode starts at \(u_0 = r\), and the agent cannot leave \(W\). The agent has seven actions: pan up, down, left or right by one tile, zoom in to a child, zoom out to the parent, or stay. Moves are deterministic. The agent sees neither pixels nor the annotation. It observes

\begin{equation}
o_t = \big(\phi(u_t),\ \{\phi(v)\}_{v \in N(u_t)},\ p_t\big),
\end{equation}

where \(\phi\) is a frozen pretrained encoder that turns a tile into a feature vector, \(N(u)\) holds the six tiles one move away from \(u\) (four neighbours, the child reached by zooming in, and the parent) and \(p_t\) is the agent's position in the pyramid.

\textbf{Goal.} A tile is a \emph{success tile} if it lies at 20$\times$ and tumour covers enough of it:

\begin{equation}
g(u) = \mathbf{1}\big[\ell(u) = K\big] \cdot \mathbf{1}\big[\,|u \cap T| \,/\, |u| \ge \tau_c\,\big],
\end{equation}

where the threshold \(\tau_c\) depends on the lesion class \(c\) of the slide (Sec. III-C).\begin{table}[!h]\centering\scriptsize\setlength{\tabcolsep}{3pt}\caption{Cohorts and slides used in HistoGym.}\label{tbl:data}
\begin{tabular}{@{}l l r r c l@{}}
\toprule
Cohort & Tissue & Train & Eval. & Ma / Mi / ITC & Role\tabularnewline
\midrule

CAMELYON16 & lymph node & 98 & 47 & 20 / 23 / 4 & main cohort\tabularnewline
CAMELYON17 & lymph node & --- & 40 & 17 / 13 / 10 & five hospitals\tabularnewline
PANDA & prostate biopsy & 350 & 150 & --- & second organ\tabularnewline
PathoGaze1.0 & lymph node & --- & 46 & --- & pathologist reference\tabularnewline
\bottomrule
\end{tabular}
\par\vspace{2pt}\parbox{\linewidth}{\scriptsize Slides with tumour only. Ma / Mi / ITC: evaluation slides with macro-metastases, micro-metastases and isolated tumour cells.}\end{table}
The episode ends at the first step \(t_{\mathrm{end}}\) at which the agent stands on a success tile, or at a step limit \(H\). We require 20$\times$ because pathology encoders are trained there and micro-metastases are confirmed there. This is stricter than practice, where a macro-metastasis is often recognised at 2.5--10$\times$, so the pathologist reference is scored under two rules (Sec. III-E).

\textbf{Cost.} Every tile whose features or image a method receives is counted once. The \emph{observation budget} of an episode is

\begin{equation}
B = \Big|\bigcup_{t=0}^{t_{\mathrm{end}}} \big(\{u_t\} \cup N(u_t)\big)\Big| .
\end{equation}

For a method that is not an agent, \(B\) counts every tile it scores.

\textbf{Reward.} Learning agents receive

\begin{equation}
r_t = 10\, g(u_{t+1}) - 0.05 + 5\,\big(\Phi(s_{t+1}) - \Phi(s_t)\big),
\end{equation}

that is, +10 for success, a small cost per step and a shaping bonus for moving closer to the lesion \cite{pbrs}. The potential is \(\Phi(s) = -(d(s) + h(s)) \in [-2, 0]\), where \(d\) is the tile distance to tumour at the current level, capped at 16 and scaled to \([0, 1]\), and \(h\) is the fraction of levels still to descend when the agent is above tumour and 1 otherwise. Without the bonus, PPO never succeeds from 8 mm or from the whole slide (Table VI). Only the reward uses the annotation; the observation never does.

\begin{table}[!b]\centering\scriptsize\setlength{\tabcolsep}{3pt}\caption{Methods compared in HistoGym and what guides each of them.}\label{tbl:methods}
\begin{tabular}{@{}>{\raggedright\arraybackslash}p{0.21\columnwidth}>{\raggedright\arraybackslash}p{0.37\columnwidth}>{\raggedright\arraybackslash}p{0.36\columnwidth}@{}}
\toprule
Family & Methods & What tells it where to look\tabularnewline
\midrule

Reinforcement learning & PPO (defaults, tuned), recurrent PPO, DQN, QR-DQN & the reward, at the end of an episode\tabularnewline
Imitation learning & behaviour cloning, DAgger & the oracle's move, at every step\tabularnewline
VLM agents & Qwen3.7-plus, DeepSeek-flash & pretraining only; no slide labels\tabularnewline
Label-free scan & surprise scan & reconstruction error of the features seen\tabularnewline
Classifier-guided & classifier descent, beam (\(b\) = 2--8), coarse level + descent & tile labels: a score for every candidate\tabularnewline
Reads every tile & 20$\times$ tile scorer, ABMIL & tile or slide labels; no navigation\tabularnewline
\emph{Controls} & tuned PPO + scores, + four children, + both & the reward, plus what classifier descent compares\tabularnewline
\emph{References} & oracle, random walk, pathologists & the annotation; nothing; training and experience\tabularnewline
\bottomrule
\end{tabular}
\par\vspace{2pt}\parbox{\linewidth}{\scriptsize The first four families are the \emph{agents without a tile classifier} of Table IV.}\end{table}

\subsection{Datasets}\label{datasets}

HistoGym uses three public cohorts and one public record of pathologists' viewing (Table II). The main cohort is CAMELYON16 \cite{camelyon16}, sentinel lymph nodes of breast-cancer patients. Its 98 training slides with metastases train every learned method, and the 47 slides with metastases in the official test set are used for evaluation. Lesion classes come from Camelyon+ \cite{camelyonplus}, which grades each slide by its largest lesion: macro-metastasis (\textgreater{} 2 mm), micro-metastasis (0.2--2 mm) or isolated tumour cells (ITC; $\le$ 0.2 mm or $\le$ 200 cells). Forty slides with metastases from the five hospitals of CAMELYON17 \cite{camelyon17} test robustness to the scanning centre, and 500 prostate biopsies from PANDA \cite{panda} test a second organ. PathoGaze1.0 \cite{pathogaze} recorded the screen views of 19 pathologists who diagnosed 46 of the 47 evaluation slides in a digital viewer (506 readings). We did not run a reader study; we re-score these public recordings on our tile grid (Sec. III-E). This study used only public, de-identified data.

\begin{table*}[t]\centering\fontsize{5.3}{6.2}\selectfont\setlength{\tabcolsep}{2.78pt}\renewcommand{\arraystretch}{1.02}
\caption{Success rate of every method by starting window and lesion size}\label{tbl:main}
\begin{tabular}{@{}l r cccc cccc cccc cccc cccc cccc cccc cccc cccc@{}}\toprule
 & & \multicolumn{4}{c}{0.25 mm} & \multicolumn{4}{c}{0.5 mm} & \multicolumn{4}{c}{1 mm} & \multicolumn{4}{c}{2 mm} & \multicolumn{4}{c}{4 mm} & \multicolumn{4}{c}{8 mm} & \multicolumn{4}{c}{16 mm} & \multicolumn{4}{c}{32 mm} & \multicolumn{4}{c}{whole slide}\\
\cmidrule(lr){3-6} \cmidrule(lr){7-10} \cmidrule(lr){11-14} \cmidrule(lr){15-18} \cmidrule(lr){19-22} \cmidrule(lr){23-26} \cmidrule(lr){27-30} \cmidrule(lr){31-34} \cmidrule(lr){35-38}
Method & Tiles & All & Ma & Mi & IT & All & Ma & Mi & IT & All & Ma & Mi & IT & All & Ma & Mi & IT & All & Ma & Mi & IT & All & Ma & Mi & IT & All & Ma & Mi & IT & All & Ma & Mi & IT & All & Ma & Mi & IT\\\midrule
\multicolumn{38}{@{}l}{\color{agentblue}\textbf{Agents without a tile classifier}}\\
PPO, defaults & 9 & \cellcolor{black!29}\textbf{.95} & \cellcolor{black!29}.95 & \cellcolor{black!29}.96 & \cellcolor{black!27}.90 & \cellcolor{black!27}\textbf{.88} & \cellcolor{black!27}.88 & \cellcolor{black!27}.89 & \cellcolor{black!24}.77 & \cellcolor{black!22}\textbf{.70} & \cellcolor{black!25}.81 & \cellcolor{black!20}.64 & \cellcolor{black!15}.43 & \cellcolor{black!20}\textbf{.62} & \cellcolor{black!25}.81 & \cellcolor{black!16}.49 & \cellcolor{black!7}.14 & \cellcolor{black!12}\textbf{.32} & \cellcolor{black!16}.48 & \cellcolor{black!8}.20 & \cellcolor{black!3}.01 & \cellcolor{black!5}\textbf{.09} & \cellcolor{black!7}.16 & \cellcolor{black!3}.02 & \cellcolor{black!3}.00 & \cellcolor{black!3}\textbf{.01} & \cellcolor{black!4}.03 & \cellcolor{black!3}.00 & \cellcolor{black!3}.00 & \cellcolor{black!3}\textbf{.01} & \cellcolor{black!3}.01 & \cellcolor{black!3}.00 & \cellcolor{black!3}.00 & \cellcolor{black!3}\textbf{.00} & \cellcolor{black!3}.00 & \cellcolor{black!3}.00 & \cellcolor{black!3}.00\\
PPO, tuned\smash{$^\dagger$} & 69 & \cellcolor{black!29}\textbf{.98} & \cellcolor{black!30}.98 & \cellcolor{black!30}.99 & \cellcolor{black!27}.89 & \cellcolor{black!28}\textbf{.91} & \cellcolor{black!28}.92 & \cellcolor{black!28}.92 & \cellcolor{black!25}.81 & \cellcolor{black!26}\textbf{.83} & \cellcolor{black!27}.88 & \cellcolor{black!26}.84 & \cellcolor{black!16}.48 & \cellcolor{black!23}\textbf{.75} & \cellcolor{black!27}.89 & \cellcolor{black!21}.67 & \cellcolor{black!12}.34 & \cellcolor{black!20}\textbf{.61} & \cellcolor{black!24}.79 & \cellcolor{black!16}.50 & \cellcolor{black!7}.14 & \cellcolor{black!14}\textbf{.42} & \cellcolor{black!19}.59 & \cellcolor{black!11}.30 & \cellcolor{black!3}.01 & \cellcolor{black!13}\textbf{.38} & \cellcolor{black!20}.62 & \cellcolor{black!7}.17 & \cellcolor{black!4}.03 & \cellcolor{black!9}\textbf{.20} & \cellcolor{black!14}.39 & \cellcolor{black!4}.03 & \cellcolor{black!3}.01 & \cellcolor{black!8}\textbf{.18} & \cellcolor{black!13}.38 & \cellcolor{black!4}.04 & \cellcolor{black!3}.00\\
Recurrent PPO & 7 & \cellcolor{black!28}\textbf{.93} & \cellcolor{black!29}.96 & \cellcolor{black!28}.93 & \cellcolor{black!25}.82 & \cellcolor{black!25}\textbf{.80} & \cellcolor{black!26}.84 & \cellcolor{black!24}.78 & \cellcolor{black!22}.72 & \cellcolor{black!17}\textbf{.51} & \cellcolor{black!20}.64 & \cellcolor{black!15}.44 & \cellcolor{black!6}.12 & \cellcolor{black!13}\textbf{.36} & \cellcolor{black!18}.57 & \cellcolor{black!8}.19 & \cellcolor{black!3}.01 & \cellcolor{black!6}\textbf{.10} & \cellcolor{black!7}.16 & \cellcolor{black!4}.05 & \cellcolor{black!3}.00 & \cellcolor{black!3}\textbf{.00} & \cellcolor{black!3}.00 & \cellcolor{black!3}.00 & \cellcolor{black!3}.00 & \cellcolor{black!3}\textbf{.00} & \cellcolor{black!3}.00 & \cellcolor{black!3}.00 & \cellcolor{black!3}.00 & \cellcolor{black!3}\textbf{.00} & \cellcolor{black!3}.00 & \cellcolor{black!3}.00 & \cellcolor{black!3}.00 & \cellcolor{black!3}\textbf{.00} & \cellcolor{black!3}.00 & \cellcolor{black!3}.00 & \cellcolor{black!3}.00\\
DQN & 23 & \cellcolor{black!22}\textbf{.71} & \cellcolor{black!23}.76 & \cellcolor{black!22}.71 & \cellcolor{black!16}.47 & \cellcolor{black!15}\textbf{.43} & \cellcolor{black!20}.63 & \cellcolor{black!10}.26 & \cellcolor{black!10}.26 & \cellcolor{black!9}\textbf{.24} & \cellcolor{black!13}.39 & \cellcolor{black!6}.13 & \cellcolor{black!5}.07 & \cellcolor{black!5}\textbf{.09} & \cellcolor{black!7}.15 & \cellcolor{black!4}.04 & \cellcolor{black!3}.01 & \cellcolor{black!7}\textbf{.16} & \cellcolor{black!10}.26 & \cellcolor{black!5}.06 & \cellcolor{black!3}.00 & \cellcolor{black!5}\textbf{.08} & \cellcolor{black!7}.13 & \cellcolor{black!4}.02 & \cellcolor{black!3}.00 & \cellcolor{black!4}\textbf{.02} & \cellcolor{black!4}.05 & \cellcolor{black!3}.00 & \cellcolor{black!3}.00 & \cellcolor{black!3}\textbf{.01} & \cellcolor{black!3}.02 & \cellcolor{black!3}.00 & \cellcolor{black!3}.00 & \cellcolor{black!3}\textbf{.01} & \cellcolor{black!4}.02 & \cellcolor{black!3}.00 & \cellcolor{black!3}.00\\
QR-DQN\smash{$^\P$} & 24 & \cellcolor{black!26}\textbf{.83} & \cellcolor{black!27}.89 & \cellcolor{black!24}.78 & \cellcolor{black!25}.83 & \cellcolor{black!15}\textbf{.43} & \cellcolor{black!19}.58 & \cellcolor{black!11}.29 & \cellcolor{black!14}.40 & \cellcolor{black!13}\textbf{.38} & \cellcolor{black!18}.56 & \cellcolor{black!10}.26 & \cellcolor{black!5}.08 & \cellcolor{black!10}\textbf{.26} & \cellcolor{black!15}.44 & \cellcolor{black!6}.10 & \cellcolor{black!3}.00 & \cellcolor{black!9}\textbf{.23} & \cellcolor{black!13}.38 & \cellcolor{black!5}.09 & \cellcolor{black!3}.00 & \cellcolor{black!7}\textbf{.13} & \cellcolor{black!9}.24 & \cellcolor{black!4}.03 & \cellcolor{black!3}.00 & \cellcolor{black!6}\textbf{.13} & \cellcolor{black!10}.25 & \cellcolor{black!3}.01 & \cellcolor{black!3}.00 & \cellcolor{black!5}\textbf{.08} & \cellcolor{black!8}.17 & \cellcolor{black!3}.00 & \cellcolor{black!3}.00 & \cellcolor{black!4}\textbf{.06} & \cellcolor{black!6}.13 & \cellcolor{black!3}.00 & \cellcolor{black!3}.00\\
Behaviour cloning & 74 & \cellcolor{black!30}\textbf{.99} & \cellcolor{black!30}1 & \cellcolor{black!30}.99 & \cellcolor{black!29}.96 & \cellcolor{black!26}\textbf{.87} & \cellcolor{black!28}.92 & \cellcolor{black!26}.84 & \cellcolor{black!23}.74 & \cellcolor{black!24}\textbf{.78} & \cellcolor{black!27}.87 & \cellcolor{black!23}.75 & \cellcolor{black!12}.33 & \cellcolor{black!20}\textbf{.63} & \cellcolor{black!25}.81 & \cellcolor{black!17}.51 & \cellcolor{black!7}.16 & \cellcolor{black!16}\textbf{.47} & \cellcolor{black!21}.65 & \cellcolor{black!12}.33 & \cellcolor{black!5}.08 & \cellcolor{black!10}\textbf{.25} & \cellcolor{black!14}.39 & \cellcolor{black!6}.12 & \cellcolor{black!4}.03 & \cellcolor{black!6}\textbf{.12} & \cellcolor{black!9}.21 & \cellcolor{black!4}.03 & \cellcolor{black!4}.03 & \cellcolor{black!5}\textbf{.08} & \cellcolor{black!7}.16 & \cellcolor{black!3}.01 & \cellcolor{black!3}.00 & \cellcolor{black!5}\textbf{.06} & \cellcolor{black!7}.13 & \cellcolor{black!3}.02 & \cellcolor{black!3}.00\\
DAgger & 66 & \cellcolor{black!29}\textbf{.98} & \cellcolor{black!30}1 & \cellcolor{black!29}.98 & \cellcolor{black!26}.87 & \cellcolor{black!25}\textbf{.82} & \cellcolor{black!28}.91 & \cellcolor{black!24}.77 & \cellcolor{black!19}.58 & \cellcolor{black!22}\textbf{.71} & \cellcolor{black!25}.81 & \cellcolor{black!21}.67 & \cellcolor{black!10}.27 & \cellcolor{black!19}\textbf{.58} & \cellcolor{black!24}.79 & \cellcolor{black!15}.43 & \cellcolor{black!6}.11 & \cellcolor{black!16}\textbf{.50} & \cellcolor{black!22}.71 & \cellcolor{black!12}.33 & \cellcolor{black!5}.08 & \cellcolor{black!13}\textbf{.35} & \cellcolor{black!17}.53 & \cellcolor{black!8}.20 & \cellcolor{black!3}.01 & \cellcolor{black!12}\textbf{.32} & \cellcolor{black!18}.55 & \cellcolor{black!6}.10 & \cellcolor{black!3}.00 & \cellcolor{black!9}\textbf{.24} & \cellcolor{black!15}.45 & \cellcolor{black!4}.04 & \cellcolor{black!4}.02 & \cellcolor{black!10}\textbf{.24} & \cellcolor{black!16}.50 & \cellcolor{black!5}.06 & \cellcolor{black!3}.00\\
VLM, DeepSeek\smash{$^\ddagger$} & 95 & \cellcolor{black!29}\textbf{.98} & \cellcolor{black!29}.97 & \cellcolor{black!29}.98 & \cellcolor{black!30}1 & \cellcolor{black!27}\textbf{.88} & \cellcolor{black!29}.97 & \cellcolor{black!25}.81 & \cellcolor{black!21}.67 & \cellcolor{black!22}\textbf{.70} & \cellcolor{black!25}.82 & \cellcolor{black!20}.64 & \cellcolor{black!12}.33 & \cellcolor{black!16}\textbf{.50} & \cellcolor{black!24}.78 & \cellcolor{black!11}.29 & \cellcolor{black!3}.00 & \cellcolor{black!15}\textbf{.44} & \cellcolor{black!20}.62 & \cellcolor{black!11}.31 & \cellcolor{black!3}.00 & \cellcolor{black!9}\textbf{.23} & \cellcolor{black!12}.35 & \cellcolor{black!6}.11 & \cellcolor{black!3}.00 & \cellcolor{black!11}\textbf{.30} & \cellcolor{black!14}.39 & \cellcolor{black!10}.24 & \cellcolor{black!3}.00 & \cellcolor{black!10}\textbf{.24} & \cellcolor{black!13}.37 & \cellcolor{black!7}.14 & \cellcolor{black!3}.00 & \cellcolor{black!9}\textbf{.21} & \cellcolor{black!12}.35 & \cellcolor{black!7}.13 & \cellcolor{black!3}.00\\
VLM, Qwen\smash{$^\ddagger$} & 82 & \cellcolor{black!29}\textbf{.98} & \cellcolor{black!29}.97 & \cellcolor{black!29}.98 & \cellcolor{black!30}1 & \cellcolor{black!24}\textbf{.79} & \cellcolor{black!27}.90 & \cellcolor{black!22}.70 & \cellcolor{black!21}.67 & \cellcolor{black!21}\textbf{.68} & \cellcolor{black!25}.80 & \cellcolor{black!20}.62 & \cellcolor{black!12}.33 & \cellcolor{black!16}\textbf{.48} & \cellcolor{black!23}.75 & \cellcolor{black!10}.26 & \cellcolor{black!3}.00 & \cellcolor{black!12}\textbf{.32} & \cellcolor{black!16}.50 & \cellcolor{black!8}.17 & \cellcolor{black!3}.00 & \cellcolor{black!7}\textbf{.14} & \cellcolor{black!10}.25 & \cellcolor{black!4}.03 & \cellcolor{black!3}.00 & \cellcolor{black!11}\textbf{.30} & \cellcolor{black!14}.42 & \cellcolor{black!9}.21 & \cellcolor{black!3}.00 & \cellcolor{black!7}\textbf{.16} & \cellcolor{black!11}.30 & \cellcolor{black!4}.04 & \cellcolor{black!3}.00 & \cellcolor{black!9}\textbf{.21} & \cellcolor{black!12}.35 & \cellcolor{black!7}.13 & \cellcolor{black!3}.00\\
Surprise scan & 45 & \cellcolor{black!30}\textbf{.99} & \cellcolor{black!30}1 & \cellcolor{black!29}.98 & \cellcolor{black!30}1 & \cellcolor{black!25}\textbf{.82} & \cellcolor{black!25}.82 & \cellcolor{black!26}.84 & \cellcolor{black!21}.67 & \cellcolor{black!15}\textbf{.45} & \cellcolor{black!21}.65 & \cellcolor{black!12}.33 & \cellcolor{black!3}.00 & \cellcolor{black!12}\textbf{.32} & \cellcolor{black!16}.50 & \cellcolor{black!8}.18 & \cellcolor{black!3}.00 & \cellcolor{black!10}\textbf{.27} & \cellcolor{black!16}.47 & \cellcolor{black!5}.09 & \cellcolor{black!3}.00 & \cellcolor{black!7}\textbf{.16} & \cellcolor{black!11}.30 & \cellcolor{black!4}.03 & \cellcolor{black!3}.00 & \cellcolor{black!7}\textbf{.16} & \cellcolor{black!12}.32 & \cellcolor{black!3}.00 & \cellcolor{black!3}.00 & \cellcolor{black!6}\textbf{.13} & \cellcolor{black!9}.23 & \cellcolor{black!4}.04 & \cellcolor{black!3}.00 & \cellcolor{black!6}\textbf{.11} & \cellcolor{black!10}.25 & \cellcolor{black!3}.00 & \cellcolor{black!3}.00\\
\multicolumn{38}{@{}l}{\color{black}\textbf{Tuned PPO given what classifier descent uses}}\\
\quad + scores & 75 & \cellcolor{black!29}\textbf{.97} & \cellcolor{black!30}.98 & \cellcolor{black!29}.97 & \cellcolor{black!27}.89 & \cellcolor{black!28}\textbf{.91} & \cellcolor{black!28}.92 & \cellcolor{black!28}.92 & \cellcolor{black!25}.81 & \cellcolor{black!25}\textbf{.82} & \cellcolor{black!26}.87 & \cellcolor{black!26}.84 & \cellcolor{black!15}.45 & \cellcolor{black!23}\textbf{.75} & \cellcolor{black!27}.89 & \cellcolor{black!21}.66 & \cellcolor{black!14}.42 & \cellcolor{black!20}\textbf{.62} & \cellcolor{black!25}.82 & \cellcolor{black!16}.47 & \cellcolor{black!8}.17 & \cellcolor{black!15}\textbf{.44} & \cellcolor{black!20}.62 & \cellcolor{black!11}.28 & \cellcolor{black!4}.03 & \cellcolor{black!13}\textbf{.36} & \cellcolor{black!18}.57 & \cellcolor{black!7}.16 & \cellcolor{black!4}.03 & \cellcolor{black!8}\textbf{.18} & \cellcolor{black!12}.35 & \cellcolor{black!4}.03 & \cellcolor{black!3}.00 & \cellcolor{black!10}\textbf{.26} & \cellcolor{black!18}.55 & \cellcolor{black!4}.05 & \cellcolor{black!3}.00\\
\quad + four children & 99 & \cellcolor{black!29}\textbf{.97} & \cellcolor{black!30}.99 & \cellcolor{black!29}.96 & \cellcolor{black!29}.95 & \cellcolor{black!27}\textbf{.89} & \cellcolor{black!26}.86 & \cellcolor{black!28}.94 & \cellcolor{black!22}.71 & \cellcolor{black!25}\textbf{.83} & \cellcolor{black!26}.86 & \cellcolor{black!26}.84 & \cellcolor{black!18}.57 & \cellcolor{black!24}\textbf{.78} & \cellcolor{black!27}.88 & \cellcolor{black!22}.72 & \cellcolor{black!16}.50 & \cellcolor{black!20}\textbf{.62} & \cellcolor{black!25}.81 & \cellcolor{black!16}.47 & \cellcolor{black!7}.15 & \cellcolor{black!16}\textbf{.49} & \cellcolor{black!21}.68 & \cellcolor{black!12}.34 & \cellcolor{black!3}.00 & \cellcolor{black!14}\textbf{.39} & \cellcolor{black!20}.62 & \cellcolor{black!8}.19 & \cellcolor{black!4}.04 & \cellcolor{black!12}\textbf{.34} & \cellcolor{black!19}.59 & \cellcolor{black!6}.11 & \cellcolor{black!3}.00 & \cellcolor{black!9}\textbf{.22} & \cellcolor{black!16}.48 & \cellcolor{black!4}.03 & \cellcolor{black!3}.00\\
\quad + both & 101 & \cellcolor{black!29}\textbf{.97} & \cellcolor{black!30}.99 & \cellcolor{black!29}.97 & \cellcolor{black!28}.92 & \cellcolor{black!28}\textbf{.91} & \cellcolor{black!27}.89 & \cellcolor{black!29}.95 & \cellcolor{black!24}.76 & \cellcolor{black!25}\textbf{.82} & \cellcolor{black!27}.87 & \cellcolor{black!25}.82 & \cellcolor{black!18}.54 & \cellcolor{black!23}\textbf{.73} & \cellcolor{black!26}.86 & \cellcolor{black!20}.64 & \cellcolor{black!14}.42 & \cellcolor{black!20}\textbf{.62} & \cellcolor{black!24}.77 & \cellcolor{black!17}.53 & \cellcolor{black!8}.20 & \cellcolor{black!16}\textbf{.46} & \cellcolor{black!21}.68 & \cellcolor{black!10}.27 & \cellcolor{black!4}.04 & \cellcolor{black!14}\textbf{.39} & \cellcolor{black!19}.61 & \cellcolor{black!8}.20 & \cellcolor{black!4}.05 & \cellcolor{black!11}\textbf{.29} & \cellcolor{black!17}.54 & \cellcolor{black!5}.08 & \cellcolor{black!3}.01 & \cellcolor{black!8}\textbf{.20} & \cellcolor{black!15}.44 & \cellcolor{black!4}.03 & \cellcolor{black!3}.00\\
\multicolumn{38}{@{}l}{\color{clsorange}\textbf{Classifier-guided navigation}}\\
Classifier descent & 62 & \cellcolor{black!29}\textbf{.96} & \cellcolor{black!29}.97 & \cellcolor{black!28}.93 & \cellcolor{black!30}1 & \cellcolor{black!29}\textbf{.97} & \cellcolor{black!29}.97 & \cellcolor{black!29}.95 & \cellcolor{black!30}1 & \cellcolor{black!28}\textbf{.94} & \cellcolor{black!27}.90 & \cellcolor{black!30}1 & \cellcolor{black!25}.83 & \cellcolor{black!25}\textbf{.83} & \cellcolor{black!29}.95 & \cellcolor{black!24}.79 & \cellcolor{black!12}.33 & \cellcolor{black!21}\textbf{.68} & \cellcolor{black!27}.88 & \cellcolor{black!18}.54 & \cellcolor{black!8}.17 & \cellcolor{black!15}\textbf{.46} & \cellcolor{black!21}.68 & \cellcolor{black!10}.26 & \cellcolor{black!8}.20 & \cellcolor{black!16}\textbf{.47} & \cellcolor{black!21}.68 & \cellcolor{black!10}.27 & \cellcolor{black!8}.20 & \cellcolor{black!13}\textbf{.37} & \cellcolor{black!19}.60 & \cellcolor{black!7}.14 & \cellcolor{black!10}.25 & \cellcolor{black!12}\textbf{.34} & \cellcolor{black!18}.55 & \cellcolor{black!8}.17 & \cellcolor{black!10}.25\\
Beam, width 2 & 65 & \cellcolor{black!29}\textbf{.96} & \cellcolor{black!29}.97 & \cellcolor{black!29}.95 & \cellcolor{black!26}.86 & \cellcolor{black!26}\textbf{.84} & \cellcolor{black!29}.95 & \cellcolor{black!24}.77 & \cellcolor{black!21}.67 & \cellcolor{black!27}\textbf{.88} & \cellcolor{black!28}.93 & \cellcolor{black!27}.88 & \cellcolor{black!16}.50 & \cellcolor{black!27}\textbf{.88} & \cellcolor{black!29}.95 & \cellcolor{black!26}.84 & \cellcolor{black!21}.67 & \cellcolor{black!23}\textbf{.73} & \cellcolor{black!29}.95 & \cellcolor{black!18}.57 & \cellcolor{black!8}.17 & \cellcolor{black!20}\textbf{.64} & \cellcolor{black!26}.85 & \cellcolor{black!15}.46 & \cellcolor{black!8}.20 & \cellcolor{black!19}\textbf{.61} & \cellcolor{black!26}.84 & \cellcolor{black!14}.39 & \cellcolor{black!8}.20 & \cellcolor{black!17}\textbf{.53} & \cellcolor{black!24}.77 & \cellcolor{black!13}.36 & \cellcolor{black!3}.00 & \cellcolor{black!16}\textbf{.47} & \cellcolor{black!26}.85 & \cellcolor{black!9}.22 & \cellcolor{black!3}.00\\
Beam, width 8 & 204 & \cellcolor{black!30}\textbf{1} & \cellcolor{black!30}1 & \cellcolor{black!30}1 & \cellcolor{black!30}1 & \cellcolor{black!28}\textbf{.94} & \cellcolor{black!29}.97 & \cellcolor{black!28}.93 & \cellcolor{black!25}.83 & \cellcolor{black!28}\textbf{.94} & \cellcolor{black!29}.95 & \cellcolor{black!29}.98 & \cellcolor{black!21}.67 & \cellcolor{black!29}\textbf{.95} & \cellcolor{black!29}.95 & \cellcolor{black!29}.97 & \cellcolor{black!25}.83 & \cellcolor{black!27}\textbf{.90} & \cellcolor{black!29}.97 & \cellcolor{black!28}.91 & \cellcolor{black!12}.33 & \cellcolor{black!26}\textbf{.84} & \cellcolor{black!29}.95 & \cellcolor{black!24}.77 & \cellcolor{black!14}.40 & \cellcolor{black!25}\textbf{.82} & \cellcolor{black!29}.95 & \cellcolor{black!23}.73 & \cellcolor{black!14}.40 & \cellcolor{black!21}\textbf{.68} & \cellcolor{black!26}.87 & \cellcolor{black!18}.57 & \cellcolor{black!3}.00 & \cellcolor{black!21}\textbf{.66} & \cellcolor{black!30}1 & \cellcolor{black!15}.43 & \cellcolor{black!10}.25\\
Coarse level + descent\smash{$^\S$} & 915 & \cellcolor{black!26}\textbf{.87} & \cellcolor{black!27}.88 & \cellcolor{black!26}.86 & \cellcolor{black!26}.86 & \cellcolor{black!23}\textbf{.73} & \cellcolor{black!23}.75 & \cellcolor{black!22}.70 & \cellcolor{black!25}.83 & \cellcolor{black!26}\textbf{.86} & \cellcolor{black!27}.90 & \cellcolor{black!25}.81 & \cellcolor{black!30}1 & \cellcolor{black!27}\textbf{.90} & \cellcolor{black!30}1 & \cellcolor{black!26}.87 & \cellcolor{black!16}.50 & \cellcolor{black!27}\textbf{.88} & \cellcolor{black!29}.95 & \cellcolor{black!26}.86 & \cellcolor{black!16}.50 & \cellcolor{black!27}\textbf{.90} & \cellcolor{black!30}1 & \cellcolor{black!26}.86 & \cellcolor{black!14}.40 & \cellcolor{black!28}\textbf{.91} & \cellcolor{black!29}.97 & \cellcolor{black!27}.88 & \cellcolor{black!19}.60 & \cellcolor{black!27}\textbf{.87} & \cellcolor{black!30}1 & \cellcolor{black!24}.79 & \cellcolor{black!16}.50 & \cellcolor{black!27}\textbf{.87} & \cellcolor{black!30}1 & \cellcolor{black!25}.83 & \cellcolor{black!16}.50\\
\multicolumn{38}{@{}l}{\color{readgrey}\textbf{Reads every tile}}\\
20$\times$ tile scorer\smash{$^\P$} & 13,288 & \cellcolor{black!28}\textbf{.91} & \cellcolor{black!28}.93 & \cellcolor{black!28}.91 & \cellcolor{black!26}.86 & \cellcolor{black!25}\textbf{.82} & \cellcolor{black!26}.85 & \cellcolor{black!26}.84 & \cellcolor{black!16}.50 & \cellcolor{black!26}\textbf{.84} & \cellcolor{black!27}.90 & \cellcolor{black!25}.83 & \cellcolor{black!16}.50 & \cellcolor{black!25}\textbf{.82} & \cellcolor{black!25}.82 & \cellcolor{black!26}.84 & \cellcolor{black!21}.67 & \cellcolor{black!24}\textbf{.79} & \cellcolor{black!25}.82 & \cellcolor{black!25}.80 & \cellcolor{black!16}.50 & \cellcolor{black!26}\textbf{.84} & \cellcolor{black!28}.93 & \cellcolor{black!24}.77 & \cellcolor{black!19}.60 & \cellcolor{black!25}\textbf{.82} & \cellcolor{black!28}.92 & \cellcolor{black!23}.76 & \cellcolor{black!14}.40 & \cellcolor{black!27}\textbf{.87} & \cellcolor{black!29}.97 & \cellcolor{black!25}.82 & \cellcolor{black!16}.50 & \cellcolor{black!27}\textbf{.87} & \cellcolor{black!30}1 & \cellcolor{black!25}.83 & \cellcolor{black!16}.50\\
ABMIL, top-5\smash{$^\|$} & 13,288 & \cellcolor{black!30}\textbf{1} & \cellcolor{black!30}1 & \cellcolor{black!30}1 & \cellcolor{black!30}1 & \cellcolor{black!29}\textbf{.96} & \cellcolor{black!30}1 & \cellcolor{black!27}.91 & \cellcolor{black!30}1 & \cellcolor{black!29}\textbf{.95} & \cellcolor{black!29}.95 & \cellcolor{black!30}1 & \cellcolor{black!21}.67 & \cellcolor{black!29}\textbf{.98} & \cellcolor{black!29}.97 & \cellcolor{black!30}1 & \cellcolor{black!25}.83 & \cellcolor{black!30}\textbf{.99} & \cellcolor{black!30}1 & \cellcolor{black!30}1 & \cellcolor{black!25}.83 & \cellcolor{black!30}\textbf{.99} & \cellcolor{black!30}1 & \cellcolor{black!29}.97 & \cellcolor{black!30}1 & \cellcolor{black!29}\textbf{.97} & \cellcolor{black!29}.97 & \cellcolor{black!29}.97 & \cellcolor{black!30}1 & \cellcolor{black!30}\textbf{.98} & \cellcolor{black!30}1 & \cellcolor{black!29}.96 & \cellcolor{black!30}1 & \cellcolor{black!30}\textbf{1} & \cellcolor{black!30}1 & \cellcolor{black!30}1 & \cellcolor{black!30}1\\
\multicolumn{38}{@{}l}{\color{pathgreen}\textbf{Pathologists (19 readers, 506 readings)}}\\
Lesion in view at $\geq$5$\times$ & 821 & -- & -- & -- & -- & -- & -- & -- & -- & -- & -- & -- & -- & -- & -- & -- & -- & -- & -- & -- & -- & -- & -- & -- & -- & -- & -- & -- & -- & -- & -- & -- & -- & \cellcolor{black!24}\textbf{.77} & \cellcolor{black!25}.83 & \cellcolor{black!23}.76 & \cellcolor{black!19}.59\\
\midrule\textit{Windows} & & \textit{91} & \textit{40} & \textit{44} & \textit{7} & \textit{89} & \textit{40} & \textit{43} & \textit{6} & \textit{88} & \textit{40} & \textit{42} & \textit{6} & \textit{84} & \textit{40} & \textit{38} & \textit{6} & \textit{81} & \textit{40} & \textit{35} & \textit{6} & \textit{80} & \textit{40} & \textit{35} & \textit{5} & \textit{76} & \textit{38} & \textit{33} & \textit{5} & \textit{62} & \textit{30} & \textit{28} & \textit{4} & \textit{47} & \textit{20} & \textit{23} & \textit{4}\\
\bottomrule\end{tabular}
\par\vspace{1.5pt}{\fontsize{5.6}{6.5}\selectfont All: every lesion; Ma, Mi, IT: macro-metastases, micro-metastases, isolated tumour cells. Tiles: viewed from the whole slide. $^\dagger$Tuned on the evaluation windows. $^\ddagger$One episode per window. $^\S$Scores every tissue tile at 5$\times$ first. $^\P$GigaPath-Flash features (all others: Virchow2). $^\|$Slide labels; any of its five top tiles.}
\end{table*}

\subsection{Task Construction}\label{task-construction}

\textbf{Starting window.} Difficulty has two axes (Fig. 2). The first is the size of the starting window. A window of depth \(L\) has its top tile \(L - 1\) levels above 20$\times$ and holds \(4^{L-1}\) tiles at 20$\times$. We use nine sizes: depths 2 to 9, which are 0.25 mm to 32 mm across, and the whole slide. From the 0.25-mm to the 32-mm window, the 20$\times$ area grows from 4 to 65,536 tiles, while the median shortest path to a success tile grows only from 1 to 11 moves (Fig. 2b). Window sizes therefore differ in how much tissue must be searched, not in how far the agent must walk.

\textbf{Lesion size.} The second axis is the lesion class, the difficulty that pathologists recognise (Fig. 2c). The threshold \(\tau_c\) is the largest value in \(\{0.5, 0.25, 0.1, 0.05\}\) for which every training slide of the class keeps at least three reachable success tiles: 0.5 for macro-metastases, 0.1 for micro-metastases and 0.05 for ITC. A single threshold of 0.05 would let a random walk solve 31\% of the 2-mm windows on macro-metastases; the per-class rule lowers this to 2.8\%. Success tiles fill a 0.25-mm window, but only a median 0.6\% of the whole slide for macro-metastases and under 0.03\% for micro-metastases and ITC (Fig. 2a).

\textbf{Solvable windows.} Windows follow the tile grid and are not centred on the lesion. For each slide and window size, every success tile is traced up to its ancestor at the window's top level; these ancestors are the candidate windows. A candidate is kept if a breadth-first search over the agent's moves reaches a success tile from its top tile, which holds for 97--98\% of the candidates. The search also yields the shortest path, which defines the \emph{oracle}, a reference that knows the annotation. The step limit is \(H = \mathrm{clamp}(4 m_L, 20, 100)\), where \(m_L\) is the median shortest path over the training windows of depth \(L\); it runs from 20 to 48 steps.

\textbf{Evaluation table.} Training draws the kept windows uniformly. Evaluation uses one fixed table of at most two windows per slide and window size, 698 windows in all (last row of Table IV). The table is shared by every method and seed, and the cap keeps a slide with a large lesion from dominating the score.

\begin{figure*}[t]
\centering
\includegraphics[width=\textwidth, trim=0 0.7bp 0 7.7bp, clip]{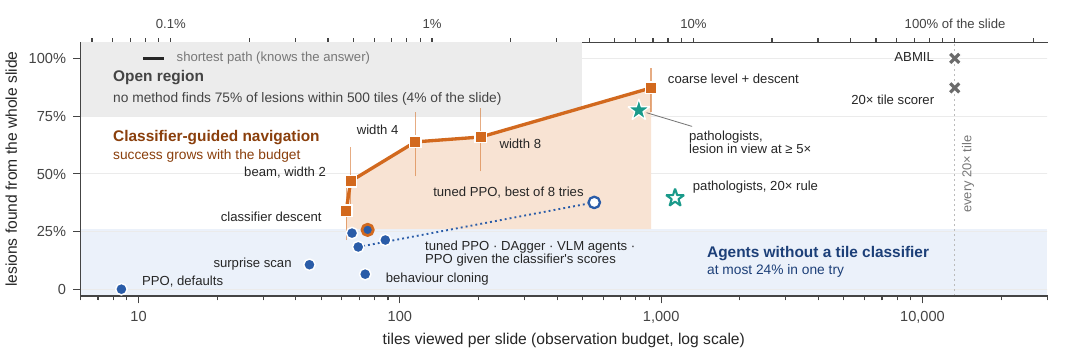}
\caption{\textbf{From the whole slide, viewing more tiles pays off only for classifier-guided methods.} Top axis: the budget as a share of the slide's 20$\times$ tiles. Orange line: the same classifiers with more candidates kept (bars: 95\% confidence intervals). Stars: pathologists under the two rules of Sec. III-E.}\label{fig:budget}
\end{figure*}

\subsection{Baseline Methods}\label{baseline-methods}

Six families of methods are compared (Table III, Fig. 1b). All receive the same tile features. They differ in what tells them where to look.

For \emph{reinforcement learning} we use proximal policy optimisation (PPO) \cite{ppo}, recurrent PPO, deep Q-networks (DQN) \cite{dqn} and quantile-regression DQN (QR-DQN) \cite{qrdqn} from Stable-Baselines3 \cite{sb3}, each with one fixed configuration. Because untuned baselines are a known hazard \cite{henderson2018}, we also tuned PPO by an 18-point search at the 8-mm window. The search was scored on the evaluation windows (Sec. V-D).

\emph{Imitation learning} copies the oracle's moves, by behaviour cloning or by DAgger \cite{dagger}, which also asks the oracle for the correct move in every state the learner itself reaches. \emph{VLM agents} are not trained. At each step they see the seven tiles as images, a thumbnail of the window with their position and the rules, and they answer with an action. The \emph{surprise scan} re-implements the label-free idea of PathNavigate \cite{pathnavigate}: while it walks one coarse level, a small network learns to reconstruct the features seen so far, and the scan zooms into the tiles it reconstructs worst.

\emph{Classifier-guided methods} use one tumour classifier per level, a logistic regression on the frozen features that predicts whether a success tile lies anywhere below a tile. It is trained on the annotation of every training tile, and this is the only family trained with tile-level labels. Three search rules use the same classifiers and differ in how many candidates they keep. Classifier descent scores the children of its tile and zooms into the best. A beam of width \(b\) keeps the best \(b\) tiles per level. Coarse level + descent scores every tissue tile at 5$\times$ and descends from the best ones.

The last family \emph{reads every tile}. The 20$\times$ tile scorer classifies every 20$\times$ tile and succeeds if its highest-scoring tile is a success tile. Attention-based MIL (ABMIL) \cite{abmil}, trained from slide labels on the 98 training slides with metastases and 50 without, succeeds if any of its five highest-attention tiles is a success tile.

Three \emph{controls} separate the classifier's information from the hand-written search rules: tuned PPO is given the classifier's score for each of its seven tiles, four zoom actions that each show their own child, or both.

\begin{figure*}[t]
\centering
\includegraphics[width=\textwidth, trim=0 0.0bp 0 1.4bp, clip]{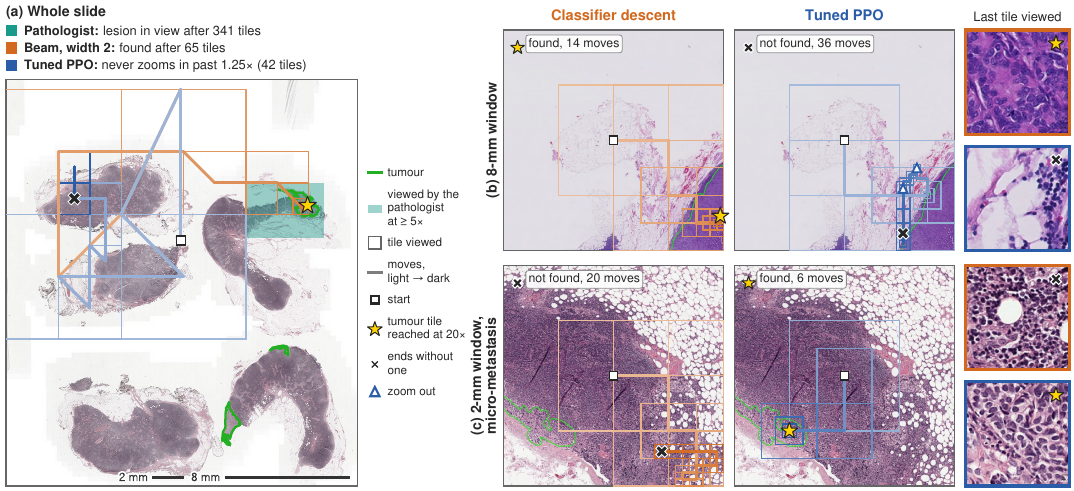}
\caption{\textbf{Classifier-guided methods reach the lesion from far away; tuned PPO finds it only when it starts nearby.} (a) One whole slide; the bars give the widths of the windows in (b) and (c). (b, c) The same window for classifier descent and for tuned PPO; right: the last tile each viewed.}\label{fig:readers}
\end{figure*}

\subsection{Evaluation Protocol}\label{evaluation-protocol}

\textbf{Success rate.} Each method runs on the fixed evaluation table, with eight episodes per window and actions sampled from its policy. For a method \(m\) and a window size \(L\) with evaluation windows \(\mathcal{W}_L\) and training seeds \(\mathcal{S}\),

\begin{equation}
\mathrm{SR}(m, L) = \frac{1}{|\mathcal{S}|\,|\mathcal{W}_L|} \sum_{\sigma \in \mathcal{S}} \sum_{w \in \mathcal{W}_L} \frac{1}{8} \sum_{e=1}^{8} g\big(u^{(\sigma, w, e)}_{t_{\mathrm{end}}}\big).
\end{equation}

RL uses three to five seeds, and deterministic methods run once per window. The budget \(B\) is averaged in the same way. Table IV gives both by window size and lesion class, and Fig. 3 plots the success rates.

\textbf{Uncertainty.} We report 95\% bootstrap confidence intervals that resample slides within each seed \cite{rliable}, because the windows of one slide are not independent. Intervals are about ±0.05 per window size and at most ±0.14, so differences below 0.1 between neighbouring window sizes are within noise.

\textbf{Pathologist reference.} A reading is a sequence of screen views \(V_1, V_2, \dots\), each a rectangle of the slide shown at a magnification \(z_i\). We map every view onto our tile grid and count the lesion as \emph{in view} at the first view that overlaps tumour at a minimum magnification \(z_{\min}\):

\begin{equation}
i^{*} = \min \{\, i : z_i \ge z_{\min},\ V_i \cap T \neq \emptyset \,\}.
\end{equation}

The reading succeeds if \(i^{*}\) exists, and its budget is the number of distinct tiles covered by \(V_1, \dots, V_{i^{*}}\). We report \(z_{\min}\) = 5$\times$, which is closer to how pathologists conclude, and \(z_{\min}\) = 20$\times$, the agents' rule. A screen view covers about 54 tiles, and the readers had no step limit and a different task, diagnosis. The reference is therefore an anchor, not an identical comparison.

\textbf{Validity.} The benchmark passes four checks. The oracle solves every episode, and a random walk never succeeds from 8 mm or from the whole slide. From the whole slide, the methods that do not read every tile range from 0 to 0.87, and none of them finds three in four lesions within 500 tiles, so the benchmark separates methods and is not solved (Secs. IV-A and IV-B). Smaller lesions are harder for the agents, as they are for pathologists (Sec. IV-C).

\subsection{Implementation Details}\label{implementation-details}

\textbf{Encoders and geometry.} Tiles are encoded by the pathology foundation model Virchow2 \cite{virchow2} unless stated; GigaPath-Flash \cite{gigapathflash}, which QR-DQN and the 20$\times$ tile scorer use, and ResNet-50 \cite{resnet} are alternatives (Sec. IV-D). The 20$\times$ level is fixed by physical pixel size, so slides scanned at other resolutions share one tile geometry. Zooming in lands on the half-grid position \((2x + 0.5,\ 2y + 0.5)\), which straddles the four children, and the agent receives the features of the top-left child.

\textbf{RL and imitation.} All agents use two hidden layers of 256 tanh units. PPO runs 128 steps per update (batch size 64, 3 epochs, learning rate \(3 \cdot 10^{-4}\), discount 0.99, clipping 0.2, no entropy bonus) for 500,000 steps in five parallel environments. Tuned PPO uses learning rate \(10^{-4}\) and 2,048 steps per update. DQN and QR-DQN use a buffer of 100,000 transitions and a target update every 1,000 steps. DAgger runs four rounds. The shaping bonus uses discount 1, not the agents' 0.99, so its policy-invariance guarantee \cite{pbrs} holds only approximately.

\textbf{Other methods.} After reaching 20$\times$, classifier descent continues best-first over neighbouring tiles. The beam and coarse level + descent do not, which explains their dip at 0.5 mm (Table IV). The VLM agents call the Qwen3.7-plus and DeepSeek-flash interfaces (October 2026) at temperature 0 without thinking mode and take their most probable action, once per window. For PANDA, cancer is Gleason pattern 3 or higher, the biopsies are drawn by tertiles of cancer fraction with \(\tau\) = 0.1, 0.5 and 0.5, and the tile classifiers are retrained.

\textbf{Reproduction.} HistoGym follows the Gymnasium interface \cite{gymnasium}, installs with \texttt{pip\ install\ histogym} and runs about 115 environment steps per second. The experiments comprise 158 training runs and 213 run-hours on two RTX 2080 Ti graphics cards. Code, window tables, checkpoints and per-episode records are released at \url{https://github.com/zhibo-liu/histogym}.

\begin{figure*}[t]
\centering
\includegraphics[width=\textwidth, trim=0 0.0bp 0 0.5bp, clip]{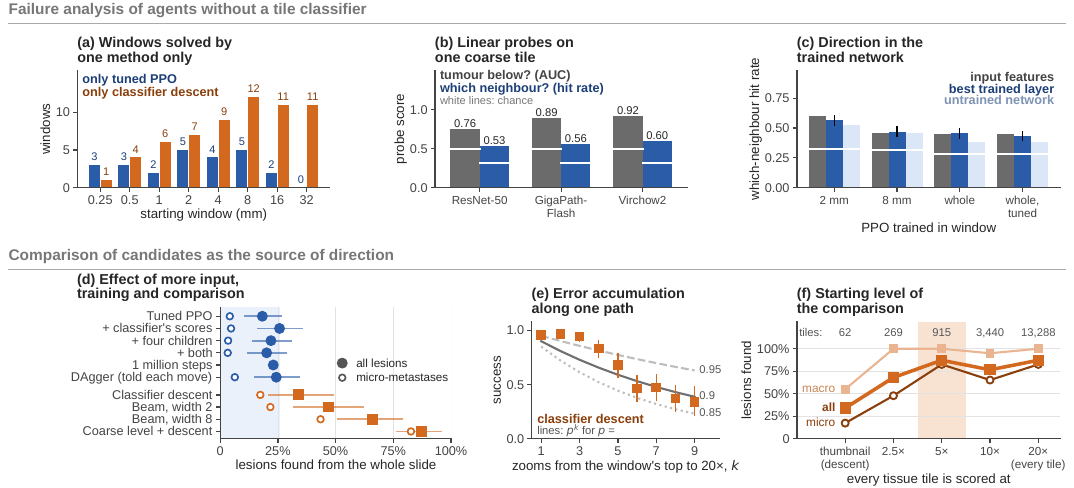}
\caption{\textbf{One low-magnification tile shows whether tumour lies below it, not which way to go; comparing candidates supplies the direction.} (b, c) White lines: chance; black bars: one standard error. (d) Bars: 95\% confidence intervals. (e) Lines: a per-zoom accuracy \(p\) compounded over \(k\) zooms.}\label{fig:why}
\end{figure*}

\section{Results}\label{results}

\subsection{Success Across Starting Windows}\label{success-across-starting-windows}

Every agent without a tile classifier finds fewer than half of the lesions once the starting window reaches 8 mm (Table IV, Fig. 3a). Tuned PPO stays above one half up to 4 mm, imitation learning and the VLM agents up to 1--2 mm, and DQN and QR-DQN only at 0.25 mm. Classifier descent, which keeps one candidate per level, also falls below one half at 8 mm. The classifier-guided methods that keep several candidates stay above one half up to 32 mm (beam of width 2, 0.53; coarse level + descent, 0.87). All of them use the same classifiers. What holds success up is therefore the number of candidates a method compares, not the classifier alone.

\subsection{Success Under an Observation Budget}\label{success-under-an-observation-budget}

From the whole slide, classifier-guided methods find more lesions the more tiles they view (Fig. 4). The beam of width 2 finds 0.47 of the lesions at about 65 tiles, half a percent of the slide, and coarse level + descent finds 0.87 at about 900 tiles (7\%). Pathologists bring the lesion into view at 5$\times$ or above in 77\% of readings after about 800 tiles; under the agents' 20$\times$ rule they do so in 40\% of readings after about 1,100 tiles. Agents without a tile classifier lie below the classifier-guided curve at every budget and reach at most 0.24. At the same 65 tiles, DAgger finds half as many lesions as this beam (0.24 against 0.47; Table VI). More attempts help little. Counting the best of eight sampled episodes, tuned PPO succeeds in 0.38 of the windows at about 550 tiles. The grey corner of Fig. 4 stays empty: no method finds three in four lesions within 500 tiles, 4\% of the slide, although the shortest path needs only about 11.

Fig. 5 shows the same contrast on tissue. From the whole slide, a pathologist with more than ten years of experience examines one region at 5$\times$ and views 341 tiles in all. A beam of width 2 reaches the same lesion after 65 tiles, and tuned PPO never zooms in past 1.25$\times$ (Fig. 5a). In an 8-mm window, both methods arrive at 1.25$\times$ on a tile that is 43\% tumour. Classifier descent steps to the neighbour with more tumour and reaches the lesion in 14 moves. Tuned PPO zooms in at once, arrives at 20$\times$ on the lesion's edge, on a tile that is less than half tumour, and then searches away from it (Fig. 5b). In a 2-mm window, the roles reverse. The micro-metastasis fills 1\% of a tile at 2.5$\times$, where classifier descent moves off it. Tuned PPO lands beside it at 5$\times$ and steps sideways onto it (Fig. 5c).

\subsection{Effect of Lesion Size}\label{effect-of-lesion-size}

From the 1-mm window on, no agent finds small lesions more often than macro-metastases, and the gap widens with the window (Table IV, Fig. 3b--d). Tuned PPO, for example, finds micro-metastases almost as often as macro-metastases at 1 mm (0.84 against 0.88), less often at 4 mm (0.50 against 0.79) and almost never at 32 mm (0.03 against 0.39). Small lesions also separate the two groups most. From the whole slide, coarse level + descent finds 0.83 of the micro-metastases, and no agent without a tile classifier finds more than 0.13.

Pathologists show the same gap, and it is the clinically important one. A micro-metastasis changes the nodal stage in breast cancer (pN1mi), whereas isolated tumour cells usually do not (pN0(i+)) \cite{ajcc}. In PathoGaze1.0, the readers brought the lesion into view in 83\%, 76\% and 59\% of readings on slides with macro-metastases, micro-metastases and ITC, and they diagnosed these slides correctly in 88\%, 36\% and 8\% of readings.

\subsection{Robustness to Hospital, Organ and Encoder}\label{robustness-to-hospital-organ-and-encoder}

The findings hold in other hospitals, in a second organ and with other encoders (Table V).

\textbf{Hospitals.} On CAMELYON17, default PPO stays within 0.05 of its CAMELYON16 scores at every window tested, although the same features identify the hospital with 97\% accuracy. The classifier-guided methods, whose classifiers never saw a CAMELYON17 slide, keep their order.

\textbf{Second organ.} In prostate biopsies, cancer covers a median 27\% of the tissue, and a whole biopsy holds about 2,700 tiles at 20$\times$, background included, against about 75,000 for a lymph-node slide (Fig. 2d). Here default PPO succeeds in most whole-biopsy episodes (0.84, against 0.00 on CAMELYON16; classifier descent, 0.87). It rarely succeeds on the six biopsies in which cancer covers less than 1\% of the tissue (0.07). Difficulty thus seems to depend on the lesion's size relative to the area to search, a hypothesis that rests on few slides.

\textbf{Encoders.} Weaker encoders lower every method and keep the order. At 2 mm, PPO falls from 0.62 with Virchow2 to 0.39 with ResNet-50 and 0.17 with raw pixels.

\section{Discussion}\label{discussion}

\subsection{Why Agents Without a Tile Classifier Fall Short}\label{why-agents-without-a-tile-classifier-fall-short}

\textbf{The agents learn to search near where they land.} We replayed all 105 PPO models and labelled every success by rules fixed in advance. In 2- to 8-mm windows, three behaviours recur in the successes of tuned PPO. It reaches a lesion that needs two or more sideways moves almost as directly as the shortest path (23--42\% of successes), arrives at 20$\times$ beside the lesion and steps sideways onto it (24--33\%), or zooms out and tries a neighbouring tile (7--26\%). Each of them responds to what the agent sees one move away, so the skill works when the lesion is close. In 2-mm windows, default PPO succeeds in 99\% of episodes when the lesion lies straight below, in 82\% when the shortest path needs one sideways move and in 48\% when it needs two or more. Counting a window as solved by PPO when at least two seeds succeed in six of eight episodes, tuned PPO alone solves 24 windows and classifier descent alone solves 61, most of them large (Fig. 6a). Fig. 5b shows one such failure.

\textbf{One low-magnification tile shows whether, not which way.} The features explain this behaviour. A linear probe on the frozen features of one coarse tile predicts whether tumour lies anywhere below the tile with an area under the ROC curve (AUC) of 0.92 (Fig. 6b). The same kind of probe picks the neighbour that leads towards the tumour only 60\% of the time, against 32\% by chance, and 45\% against 28\% from the whole slide. One view thus tells an agent whether to stay, not where to go.

\textbf{Training adds no direction.} A probe on the agents' best hidden layer finds the right neighbour no better than a probe on their input (Fig. 6c). Twice as many training steps leave tuned PPO at 0.23 from the whole slide, a curriculum that draws the training windows where success varies most \cite{sfl} reaches at most 0.24,\begin{table}[!h]\centering\scriptsize\setlength{\tabcolsep}{3pt}\caption{Robustness to hospital, encoder and organ.}\label{tbl:robust}
\begin{tabular}{@{}l rrrr@{}}
\toprule
Method & 0.5 mm & 2 mm & 8 mm & Whole\tabularnewline
\midrule

\textbf{CAMELYON17, five hospitals} & & & &\tabularnewline
\quad PPO, defaults & 0.83 & 0.59 & 0.14 & ---\tabularnewline
\quad Classifier descent & 0.97 & 0.84 & 0.69 & 0.38\tabularnewline
\quad Beam, width 8 & 0.97 & 0.94 & 0.89 & 0.68\tabularnewline
\quad Coarse level + descent & 0.81 & 0.80 & 0.84 & 0.70\tabularnewline
\addlinespace[3pt]
\textbf{CAMELYON16, other encoders} & & & &\tabularnewline
\quad PPO, GigaPath-Flash & 0.83 & 0.41 & 0.04 & 0.00\tabularnewline
\quad PPO, ResNet-50 & 0.76 & 0.39 & 0.07 & 0.00\tabularnewline
\quad PPO, raw pixels & 0.51 & 0.17 & --- & ---\tabularnewline
\quad Classifier descent, GigaPath-Flash & 0.97 & 0.74 & 0.42 & 0.28\tabularnewline
\quad Classifier descent, ResNet-50 & 0.93 & 0.60 & 0.35 & 0.17\tabularnewline
\addlinespace[3pt]
\textbf{PANDA, prostate biopsies $^\dagger$} & & & &\tabularnewline
\quad PPO, defaults & 0.90 & 0.75 & 0.76 & 0.84\tabularnewline
\quad Classifier descent & 0.95 & 0.95 & 0.87 & 0.87\tabularnewline
\quad Random walk & 0.33 & 0.03 & 0.02 & 0.00\tabularnewline
\quad PPO, defaults, on CAMELYON16 & 0.88 & 0.62 & 0.32 & 0.00\tabularnewline
\bottomrule
\end{tabular}
\par\vspace{2pt}\parbox{\linewidth}{\scriptsize Success rate by starting window. $^\dagger$ For PANDA the third column is the 4-mm window. The same methods with Virchow2 on CAMELYON16 are in Table IV.}\end{table}
and DAgger, which is told the correct move in every state it visits, reaches 0.24 (Table VI). The reward, exploration and the zoom interface are not the cause either, since no control in Table VI lifts whole-slide success above 0.24. The agents do read the tissue: with the features set to zero and only the position left, success is 0.00, and without the neighbour tiles it falls from 0.62 to 0.39.

\textbf{Direction comes from comparing candidates, and the agents do not learn to compare.} The classifier-guided methods apply the same whether-signal to several tiles and keep the best. The classifier still errs, and its errors add up. In 8-mm and whole-slide windows, the success of classifier descent is what a 0.9 chance of choosing right at each zoom would give (Fig. 6e). Keeping more candidates recovers much of the loss, which is why classifier-guided methods improve with budget (Fig. 4). The three controls of Sec. III-D give tuned PPO what classifier descent compares (Table IV). With four children, PPO stays within 0.1 of classifier descent from 2 to 32 mm. From the whole slide, all three controls stay between 0.20 and 0.26, below classifier descent (0.34), and at 0.05 or below on micro-metastases (descent, 0.17; Fig. 6d). Scores and children together do worse than scores alone (Table VI), so the agent is not short of input. It holds every number that classifier descent compares, but from the coarsest levels it does not learn to compare them.

\subsection{Validation of the Explanation}\label{validation-of-the-explanation}

The explanation makes a prediction. If direction comes from scoring and comparing candidates, and small lesions are missed because they are invisible at the top of the pyramid, then starting the comparison at a magnification where they are visible should recover them. Coarse level + descent is this test. It uses the same classifiers as classifier descent, but instead of descending from the thumbnail it first scores every tissue tile at 5$\times$, where a tile is 0.5 mm across and a micro-metastasis fills a visible part of it.

The prediction holds. From the whole slide, success rises from 0.34 to 0.87, and on micro-metastases from 0.17 to 0.83 (Table IV, Fig. 6f). This equals scoring every 20$\times$ tile (0.87 and 0.83) at 7\% of its budget, 915 against 13,288 tiles. The magnification matters more than the budget. Scanning 2.5$\times$ instead is cheaper and misses more (0.68 at 269 tiles), and scanning 10$\times$ costs more without gain (0.77 at 3,440 tiles).

The test has two limits. It reads every tissue tile of one level, which a pathologist does not, and its classifiers need tile labels. Whether slide labels alone can train such classifiers is a separate question, which we leave to follow-up work.

\begin{table}[!t]\centering\scriptsize\setlength{\tabcolsep}{3pt}\caption{Controls and paired differences.}\label{tbl:controls}
\begin{tabular}{@{}p{0.42\columnwidth}p{0.23\columnwidth}p{0.31\columnwidth}@{}}
\toprule
Control or comparison & Window & Result\tabularnewline
\midrule

\textbf{Observation (default PPO)} & &\tabularnewline
\quad Neighbour tiles removed & 2 mm & 0.62 $\rightarrow$ 0.39\tabularnewline
\quad Position only, features zeroed & 2 mm & 0.00 (random 0.03)\tabularnewline
\quad Random start tile & whole & 0.00\tabularnewline
\quad One zoom action per child & 2/8 mm/whole & 0.58/0.00/0.00\tabularnewline
\addlinespace[3pt]
\textbf{Task and reward (default PPO)} & &\tabularnewline
\quad Agent must declare success & 2 mm & 0.41 (17\% wrong)\tabularnewline
\quad Sparse reward & 2/4/8 mm/whole & 0.66/0.14/0.00/0.00\tabularnewline
\quad Entropy bonus 0.01 & 2/8 mm/whole & 0.63/0.21/0.00\tabularnewline
\addlinespace[3pt]
\textbf{Training} & &\tabularnewline
\quad Tuned PPO, 1 million steps & whole & 0.23\tabularnewline
\quad Curriculum, 0.5 mm to whole & 8 mm, then 2 mm & 0.32, then 0.03\tabularnewline
\quad Learnability curriculum & whole & 0.22--0.24\tabularnewline
\quad PPO started from DAgger & 8 mm & 0.35 $\rightarrow$ 0.14\tabularnewline
& whole & 0.24 $\rightarrow$ 0.00\tabularnewline
\addlinespace[3pt]
\textbf{Paired differences {[}95\% CI{]}} & &\tabularnewline
\quad DAgger $-$ beam, width 2 & whole & $-$0.23 {[}$-$0.34, $-$0.11{]}\tabularnewline
\quad + four children $-$ descent & 2 mm & $-$0.06 {[}$-$0.12, 0.01{]}\tabularnewline
& 8 mm & +0.02 {[}$-$0.08, 0.13{]}\tabularnewline
& whole & $-$0.12 {[}$-$0.23, $-$0.02{]}\tabularnewline
\quad + scores $-$ tuned PPO & whole & +0.07 {[}0.03, 0.12{]}\tabularnewline
\quad + scores $-$ descent & whole & $-$0.08 {[}$-$0.19, 0.01{]}\tabularnewline
\quad + both $-$ descent & whole & $-$0.14 {[}$-$0.25, $-$0.04{]}\tabularnewline
\quad + both $-$ + scores & whole & $-$0.06 {[}$-$0.09, $-$0.02{]}\tabularnewline
\bottomrule
\end{tabular}
\par\vspace{2pt}\parbox{\linewidth}{\scriptsize Paired differences: the first method minus the second on the same windows, bootstrapped over slides. \emph{Descent}: classifier descent; \emph{+ scores}, \emph{+ four children}, \emph{+ both}: the tuned-PPO controls of Table IV.}\end{table}

\subsection{Implications for Navigation Agents and for Pathology}\label{implications-for-navigation-agents-and-for-pathology}

\textbf{Navigation agents.} Every navigation model in Sec. II takes direction from outside its frozen vision model: a wider observation \cite{wsilab}, a statistic computed over the slide \cite{pathnavigate}, the prior knowledge of a language model \cite{giant,planpath} or recorded pathologist behaviour \cite{pean,pathologycot,pathpilot}. Our results suggest why: one low-magnification view does not carry direction, and the comparison that supplies it has to be built in or taught. Three sources remain untested: a wider field at the agent's current level, an encoder trained so that low-magnification features point towards tumour, and imitation of pathologists' viewing paths.

\textbf{Pathology.} HistoGym can measure what a pathologist's knowledge is worth to an agent. Pathologists know what tumour looks like; tile labels record this, and classifier-guided methods use it. They also know where to look at low magnification and in what order to read; our agents lack this, and viewing records capture it \cite{pathogaze,brunye2020,pean,pathologycot}. We expect that knowing where to look lowers the tiles needed for a given success. PathoGaze1.0 points the same way: readers with more than ten years of experience viewed a median 816 tiles per slide and residents 2,232, with similar diagnostic accuracy (0.74 and 0.71).

\subsection{Limitations}\label{limitations}

HistoGym measures localisation, not diagnosis: every slide holds a lesion, and clinical use would need negative slides and a reader study. Most results are on lymph nodes. Tuned PPO and the classifier-guided variants were chosen on the evaluation windows, so their numbers are optimistic. The probes are correlational. The pathologist reference records whether the lesion entered the view, not whether it was recognised. Finally, HistoGym 2.0 supersedes our 2024 preprint \cite{histogym2024}, which introduced the seven-action interface but no benchmark. The results of that preprint could not be reproduced because of a tile-geometry error and should no longer be used.

\section{Conclusion}\label{conclusion}

HistoGym makes whole-slide navigation measurable: one task on the image pyramid, one unit of cost and one set of public slides for agents, search rules and pathologists. Methods that score and compare candidate regions find more lesions the more they view; agents trained by reward or imitation, or driven by vision--language models, fall behind as the area to search grows. One low-magnification view shows whether tumour lies below it but not which way to move, so direction has to come from comparing candidates. Teaching agents this comparison, and finding most lesions within a few hundred tiles, are the open problems that the benchmark is released to measure.

\balance
\bibliographystyle{IEEEtran}
\bibliography{refs-build}
\end{document}